\documentclass[11pt]{article}

\usepackage[margin=1in]{geometry}
\usepackage[T1]{fontenc}
\usepackage{lmodern}
\usepackage{microtype}
\usepackage{amsmath,amssymb}
\usepackage{booktabs}
\usepackage{array}
\usepackage{multirow}
\usepackage{graphicx}
\usepackage{xcolor}
\usepackage[hyphens]{url}
\usepackage[numbers,sort&compress]{natbib}
\usepackage[colorlinks=true,linkcolor=blue!50!black,citecolor=blue!50!black,urlcolor=blue!50!black]{hyperref}
\usepackage{enumitem}
\usepackage{float}
\usepackage[font=small,labelfont=bf]{caption}
\usepackage{needspace}
\usepackage{rotating}

\newcommand{\passk}[1]{\mathrm{pass}^{#1}}
\newcolumntype{L}[1]{>{\raggedright\arraybackslash}p{#1}}

\title{Cekura Bench: Benchmarking Realtime Voice Agents\\
Under Cue-Anchored Perturbations}

\author{
  Cekura Team\\[4pt]
  Dileep Chagam \quad Luis Ojeda Aguiar \quad Shashij Gupta\\[2pt]
  Cekura\\
  \url{https://benchmarks.cekura.ai}
}

\date{}

\begin{document}
\maketitle

\begin{abstract}
Voice-agent benchmarks increasingly repeat trials and check tool calls, but few combine repeated live calls, exact checks of the values an agent writes, and perturbations scheduled at the same point in the conversation for every system. On a production phone line a model that completes a call four times in five is not usable, and the values it writes through its tools matter as much as what it says. Cekura Bench covers 82 scenarios in two workflows, clinic scheduling and a compliance-heavy Medicare intake line. Each is a live multi-turn audio call against an agent whose tools are mock backends, so the arguments it passes can be graded exactly. Interruptions, silences and noise are attached to lines of the caller's conditional script rather than to times, so a given event is scheduled at the same point in the dialogue for every system. An audit of recordings and transcripts found the scripted interruption, silence or cough executed in 460 of the 468 calls carrying one. A scenario counts only when all three of its independent calls pass an outcome judge, a deterministic tool-call check and an infrastructure check ($\passk{3}$). We evaluate 11 realtime speech configurations and a cascaded reference in one shared open-source agent, over 2,952 calls. Three configurations passing 80 to 92\% of scheduling scenarios on every attempt pass 4 to 9\% of Medicare scenarios, and on Medicare 86\% of the realtime configurations' failed calls are calls the outcome judge accepted and the tool check rejected. With a three-second pause inside a spoken phone number, 16 of 36 calls send a different number to the lookup tool, while most other scripted events co-occur with few failures. Against a cascaded reference, three realtime configurations are within statistical noise, one of them (a system we reran) numerically ahead, and the other eight score significantly lower (seven after a Holm correction over these eleven comparisons). Test cases, agent code and recordings of every call are public.
\end{abstract}

\section{Introduction}
\label{sec:intro}

A clinic that books appointments by phone runs the same few kinds of call thousands of times a week, and ends each one with a row written into a scheduling system. Deploying a speech-to-speech (S2S) model there depends on how often it handles a given call correctly and on whether the values it writes are the ones the caller gave. Public evaluation of these models has grown quickly without settling on either measurement. Benchmarks measure spoken reasoning~\citep{artificialanalysis2024bigbenchaudio}, conversational dynamics such as pausing and interruption~\citep{lin2025fullduplexbench,lin2025fullduplexbenchv2,arora2025talkingturns}, human preference~\citep{li2025mindthegap,scale2026voiceshowdown}, and task completion in customer-service domains, most prominently the voice track of Sierra's $\tau^3$-bench~\citep{sierra2026tau3,ray2026tauvoice,lin2026fullduplexbenchv3,mathur2026apexvoice,bhosale2026duplexworld}, with repeated trials only recently becoming common.

Cekura Bench consists of 82 scenarios, each a live multi-turn audio call in which a simulated caller follows a script and the agent uses tools. Every scenario runs three times and counts only when all three calls succeed ($\passk{3}$~\citep{yao2024taubench}). Both the conversation and the arguments the agent passed to its tools are graded. Because the caller follows a script, a perturbation can be attached to one of its lines and will arrive wherever the agent produces the cue that line answers, rather than at a fixed second (\S\ref{sec:related} compares this with the placement rules used elsewhere). Scripted interruptions, silences and coughs executed in 460 of the 468 calls carrying one (\S\ref{sec:caller}). We run 11 realtime speech configurations and a cascaded speech-to-text $\rightarrow$ LLM $\rightarrow$ text-to-speech reference in one shared open-source agent, for 2,952 calls.

\begin{figure}[t]
\centering
\includegraphics[width=\linewidth]{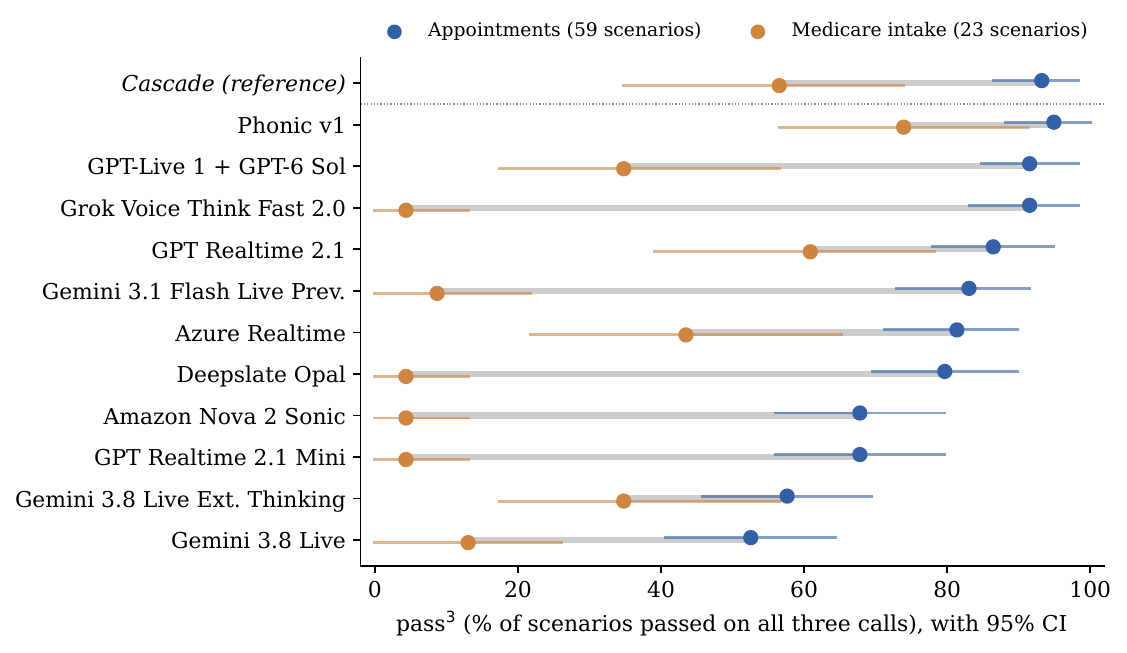}
\caption{$\passk{3}$ on each workflow, with 95\% scenario-bootstrap intervals; the grey bar joins a configuration's two scores. Every configuration scores lower on Medicare intake, though by margins that differ widely: Grok Voice Think Fast 2.0 ranks near the top on Appointments and near the bottom on Medicare, while Phonic v1, Gemini 3.8 Live Extended Thinking and GPT Realtime 2.1 change least. Medicare contributes 23 scenarios, hence the wider intervals. Sorted by Appointments.}
\label{fig:gap}
\end{figure}

Three configurations that pass 80 to 92\% of scheduling scenarios on every attempt pass 4 to 9\% of Medicare scenarios, and the two workflows order the configurations differently enough that a choice made on one is a poor guide to the other (Figure~\ref{fig:gap}). On Medicare the outcome judge and the tool check disagree systematically, accepting the conversation in 92.8 to 100\% of calls for every configuration while 86\% of the realtime configurations' failed calls are ones whose tool calls were wrong or incomplete (Figure~\ref{fig:crosstab}). Failures that co-occur with the scripted perturbations are concentrated in a few places, three scenarios accounting for two thirds of them (\S\ref{sec:perturbdamage}). Against the cascaded reference, no realtime configuration scores significantly higher, and eight score significantly lower before correcting for multiple comparisons, seven after a Holm correction over the eleven comparisons (Figure~\ref{fig:reliability}).

Two components of the evaluation predate the paper. The scenarios are authored rather than reconstructed from logged calls, but the behaviours they exercise recur across Cekura's live deployments: callers who interrupt during a read-back, who go silent when asked for an identifier, who correct a detail several turns after giving it. The outcome judge was developed and tuned against thousands of human feedback labels collected over two years of production use. Whether any of those labels were held out from the tuning is not recorded, so we audited the judge against a blind human reading of this benchmark's own calls (\S\ref{sec:limitations}).

We release the test cases, the agent definitions and tool schemas, and the recording, transcript and score of every call.

\section{Related Work}
\label{sec:related}

\paragraph{Speech and conversation benchmarks.} SUPERB and Dynamic-SUPERB~\citep{yang2021superb,huang2024dynamicsuperb,huang2024dynamicsuperb2}, AudioBench~\citep{wang2024audiobench}, AIR-Bench~\citep{yang2024airbench}, VoiceBench~\citep{chen2024voicebench}, URO-Bench~\citep{yan2025urobench}, VocalBench~\citep{liu2025vocalbench}, SD-Eval~\citep{ao2024sdeval} and VoxEval~\citep{cui2025voxeval} measure understanding and reasoning, mostly from single-turn or recorded inputs; Big Bench Audio~\citep{artificialanalysis2024bigbenchaudio} reads BIG-Bench Hard~\citep{suzgun2022bbh} items aloud. Full-Duplex-Bench~\citep{lin2025fullduplexbench,lin2025fullduplexbenchv15,lin2025fullduplexbenchv2} and Talking Turns~\citep{arora2025talkingturns} evaluate turn-taking and interruption in full-duplex models such as Moshi~\citep{defossez2024moshi}; see \citet{lu2026fdsurvey} for a survey. Their object is capability on a presented input rather than whether a task is carried through a live call.

\paragraph{Grounded voice-agent benchmarks.} Benchmarks that grade a voice agent on task completion differ chiefly in what they hold fixed across systems. One group presents fixed audio, a text benchmark read aloud or a recording of a human speaker, and scores a single response~\citep{artificialanalysis2024bigbenchaudio,chen2024voicebench,jain2025voiceagentbench,lin2026fullduplexbenchv3}. Every system hears the same waveform, though a single scored response leaves out the recovery and repair that occupy most of a transactional call. A second group has an LLM play the caller from a goal and a persona, which restores the multi-turn structure, and adds a database or tool check so that grading stays reproducible~\citep{ray2026tauvoice,bhosale2026duplexworld,meyer2026vamos,bogavelli2026evabench,mathur2026apexvoice}. A caller improvising towards a goal then phrases things differently on each run and in response to each system, so no two systems are asked quite the same thing.

$\tau$-Voice draws noise bursts, muffling and frame drops from Poisson rates over a simulated G.711 channel and has a second LLM decide, every 2\,s of simulated time, whether to interrupt or backchannel; DuplexWorld uses the same 2\,s cadence and adds distractor speech at a fixed rate. Both exchange audio in 200\,ms steps on a clock decoupled from the wall clock, which prevents a slow system from shifting an event later than a fast one, and APEX-Voice reaches a similar guarantee in a live session by authoring its barge-ins and corrections onto a shared media timeline. Each of these designs fixes an event to a moment in time, which a read-back does not occupy in any fixed way. An interruption two seconds into one lands mid-sentence for a terse agent and is still in the preamble for a verbose one.

We attach the event to a line of a conditional script instead. The caller waits for a named cue in the agent's speech and delivers the line that answers it, carrying the perturbation with it, so the interruption above arrives during the read-back however long the agent took to reach it. The offset within that turn is still fixed in time: an interruption fires a set number of seconds into the cue turn, so a terse and a verbose read-back are interrupted at different points within it. A scripted caller cannot improvise, and \S\ref{sec:limitations} returns to what that excludes. Calls run in real time against a live agent, as in APEX-Voice, VAmoS and EVA-Bench.

A scripted event can also fail to occur, which makes its execution rate worth reporting. None of the three prior benchmarks in Table~\ref{tab:related} that inject discrete runtime events states one. Our interruptions, silences and coughs executed in 460 of the 468 calls that scheduled one, and Table~\ref{tab:perturb} separates that from the narrower question of measured speech overlap, listing the perturbation types we could not verify from the audio. An event inserted into a recorded or simulated stream may well be delivered by construction, and our audit shows only that a scheduled event ran, not what the agent perceived.

Pairing a judged outcome with a tool-call match is now standard in this literature, and our tool check, which matches a trace against stateless mocks, is weaker than the final-database-state checks in $\tau$-Voice, DuplexWorld and EVA-Bench. We use the pairing to locate the calls on which the two checks disagree (\S\ref{sec:results}). Repeated trials are likewise established: $\passk{k}$ comes from $\tau$-bench~\citep{yao2024taubench}, APEX-Voice reports Reliable@3, VAmoS runs three trials, and DuplexWorld and EVA-Bench both report $\passk{k}$. FDB-v3, APEX-Voice and VAmoS include cascade baselines, as we do.

\begin{sidewaystable}
\centering
\footnotesize
\caption{Grounded voice-agent benchmarks, from our reading of each paper. Column five records what each design anchors a perturbation to. \emph{n/a}: the benchmark injects no discrete runtime event for this measure to apply to. \emph{Not reported}: applicable, but no comparable measured rate is given.}
\label{tab:related}
\setlength{\tabcolsep}{4pt}
\begin{tabular}{@{}L{1.9cm}L{2.1cm}L{2.9cm}L{2.9cm}L{1.6cm}L{1.6cm}L{1.6cm}L{2.4cm}L{1.4cm}@{}}
\toprule
Benchmark & Caller & Perturbations & How events are placed & Anchored to & Live call & Execution rate reported & Outcome check & Repeats \\
\midrule
$\tau$-Voice ($\tau^3$-bench) & LLM from a goal, TTS personas & Noise bursts, out-of-turn speech, muffling, frame drops, G.711, accents, interruptions, backchannels & Poisson rates for channel events; an LLM decides interruptions and backchannels every 2\,s & Simulated clock & No, 200\,ms simulation ticks & Not reported & Final database state, LLM judge & pass@1 \\
FDB-v3 & Recorded human speech & Natural disfluencies and self-corrections in the recording & Present in the recording & Position in the recording & Streamed recording & n/a & Tool-call match, LLM judge & pass@1 \\
APEX-Voice & LLM picks a plan, fixed line per plan & Barge-ins, overlaps, backchannels, mid-speech corrections, cancellations & Authored onto a shared media timeline, so model latency does not shift them & Media timeline & Yes, 40\,ms frames & Not reported & Target state, artifact fields, LLM judge & Reliable@3 \\
DuplexWorld & LLM from a goal & Noise, bursts, frame drops, muffling, distractor speech, interruptions, backchannels & An LLM decides interruptions every 2\,s; distractors at 0.7/min; degraded channel only & Simulated clock & No, 200\,ms simulation ticks & Not reported & State hash, gold action, judged assertion & $\passk{3}$, $n=5$ \\
VAmoS & LLM from a goal, synthetic voice & None injected; accents and pressure written into the scenario & n/a & n/a & Yes, phone calls & n/a & LLM judge over transcript, tool trace and SQL rows & 3 trials \\
EVA-Bench & LLM guided by a decision tree & Accents, background noise, connection degradation; no interruptions & Applied as conditions on the whole call & n/a & Yes & n/a & Database state hash, LLM and audio judges & $\passk{k}$ \\
\textbf{Cekura Bench} & LLM following a \textbf{conditional script}, cue to line & Interruptions, silences, coughs, background noise, packet loss, accents, caller corrections & \textbf{Attached to a script line; scheduled to fire when the agent produces that cue} & \textbf{The agent's cue} & Yes & \textbf{Selected events: 460 of 468 calls}$^{\dagger}$ & LLM judge and trace match against stateless mocks, both required & $\passk{3}$ \\
\bottomrule
\end{tabular}

\vspace{2pt}
\footnotesize $^{\dagger}$Interruption, silence and cough scenarios only; background noise and packet loss were not verified from the audio. Table~\ref{tab:perturb} gives the breakdown and separates execution from measured speech overlap.
\end{sidewaystable}

\paragraph{Metrics and practice.} pass@$k$~\citep{chen2021codex} rewards any success among $k$ attempts; $\passk{k}$~\citep{yao2024taubench} requires all $k$. We score the conversational outcome with an LLM judge~\citep{zheng2023mtbench,chiang2024chatbotarena}, whose reliability on speech is itself under study~\citep{manakul2025audiojudge}. The caller is simulated~\citep{schatzmann2006usersim,davidson2023usersim}, intervals are clustered bootstraps~\citep{efron1979bootstrap,bisani2004bootstrap,miller2024errorbars}, and releases are versioned and carry a canary string~\citep{srivastava2023bigbench,sainz2023contamination}.

\section{Benchmark}

\begin{figure}[t]
\centering
\includegraphics[width=\linewidth]{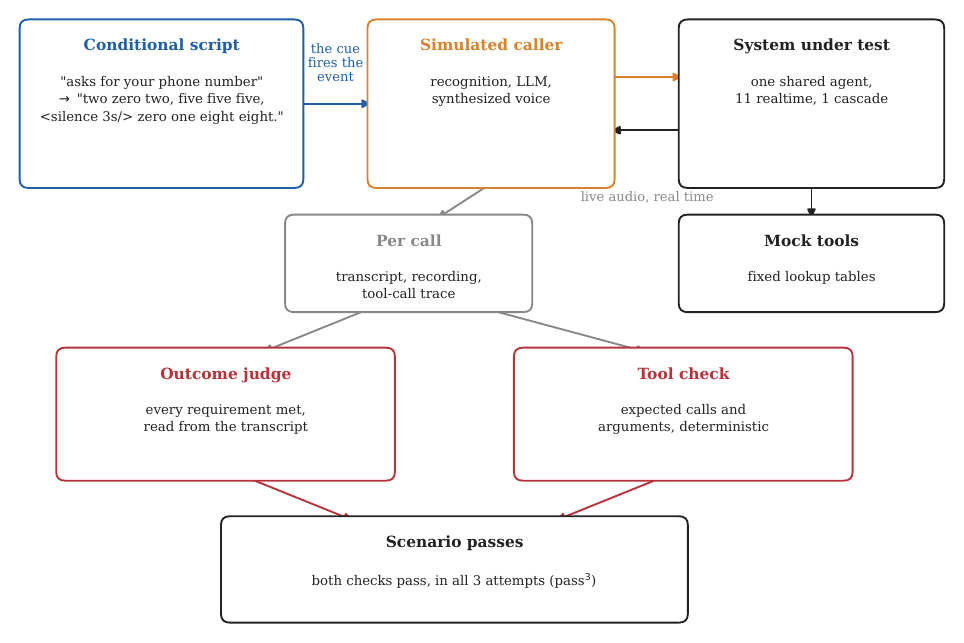}
\caption{How a scenario becomes a score. Each line of the conditional script names a cue in the agent's speech and the caller's reply to it; a line may additionally carry an event, here a three-second silence. Caller and system exchange audio in real time. Every call leaves a transcript, a recording and a tool-call trace. An outcome judge and a deterministic tool check score these separately, alongside an infrastructure check, and a scenario counts only when every check passes on all three attempts.}
\label{fig:setup}
\end{figure}
\label{sec:benchmark}

\subsection{Workflows}

Both workflows use one assistant persona with a fixed system prompt, first message and four tools (Table~\ref{tab:suites}). Appointments is a short scheduling task; Medicare intake is long, rule-heavy and writes many fields.

\begin{table}[t]
\centering
\small
\caption{The two workflows. Call length: median over all 12 systems (10th--90th percentile).}
\label{tab:suites}
\begin{tabular}{@{}L{3.2cm}L{5.4cm}L{5.4cm}@{}}
\toprule
 & \textbf{Appointments} & \textbf{Medicare intake} \\
\midrule
Task & Scheduling desk at a family clinic & Intake and routing line for a Medicare brokerage \\
Scenarios & 59 & 23 \\
System prompt & 1,382 words; 5-step flow & 5,038 words; 7-step flow \\
Rules & Book, reschedule, cancel, look up & Recording notice, marketing disclaimer, consent, safe fields, no advice \\
Tools & 4 tools, 1--3 parameters each & 4 tools, 7--16 parameters each \\
Call length & 98\,s (70--134\,s) & 155\,s (62--206\,s) \\
\bottomrule
\end{tabular}
\end{table}

\subsection{Scenarios and mock tools}

Each scenario specifies a caller script and profile, an expected outcome, and the expected tool calls. Scenarios are identified throughout by a workflow letter and a number, AS for Appointments and MS for Medicare intake, so that AS58 and MS79 name particular scripts. Scenarios cover routine transactions, multiple requests in one call, caller corrections, acoustic disruptions, interruptions, tool failures and safety boundaries; Medicare scenarios add disclosure, consent, caregiver authority and routing (Appendix Table~\ref{tab:categories}). All identities and records are fictitious. The scenarios are authored rather than extracted from logged calls, but the behaviours they exercise are drawn from failure modes seen across production voice deployments. Scenarios were refined against pilot runs to remove cases where the simulated caller, rather than the agent, left the script; any change that affected scoring was rerun for every system.

Tools are served from fixed lookup tables (26 and 65 rows). A call resolves by exact match, otherwise to the nearest row above a fuzzy-similarity threshold, otherwise to an explicit \texttt{no\_match}; Appendix~\ref{app:scoring} gives the details. Tables are stateless, so multi-step state is scored from the trace of tool calls.

\subsection{Simulated caller and cue-anchored perturbations}
\label{sec:caller}

The caller is an LLM-driven agent that hears the agent through streaming speech recognition and speaks through a commercial text-to-speech voice. Each scenario is a \emph{conditional script}: a list of cues (``the agent asks for your phone number'') and what the caller says when it hears each one. A caller line can carry an event tag such as \texttt{<interruption time="2s"/>}, \texttt{<silence time="6s"/>} or \texttt{<noise sound="cough"/>}, or add background noise or packet loss.

We measured whether events fire as scripted, using the inline event markers in each call's transcript and the per-channel speech activity of its recording (Table~\ref{tab:perturb}). Interruptions fired in 247 of 252 calls. In four of the other five the agent never produced the cue, and in one it folded the cue into a longer turn and the caller answered without interrupting. Silences and coughs fired in 213 of 216 calls; in two of the other three the agent never produced the cue, and in one, a cough scenario (AS53), the agent spoke into the caller's scripted pause and the cough that followed it is not marked. Per scenario, the median interruption began 0.2 to 0.6\,s after the scripted offset into the agent's turn. On the recording, the caller was speaking during the agent's turn in 235 of the 247 interruptions; in the remaining 12 the scripted line was delivered without measured overlap. An event fires again if the agent repeats its cue: an agent that cuts into a scripted pause and re-asks hears the line, and the pause, again.

\begin{table}[t]
\centering
\small
\caption{Execution of scripted events, over calls from all 12 systems and three attempts.}
\label{tab:perturb}
\begin{tabular}{@{}L{3.4cm}rrL{7.0cm}@{}}
\toprule
Event & Scenarios & Calls & Result \\
\midrule
Interruption & 7 & 252 & Fired in 247; in 5 the agent's turn did not match the cue as scripted. Scenario medians 0.2 to 0.6\,s after the scripted offset \\
Silence or cough & 6 & 216 & Fired in 213; in 2 the agent never produced the cue, in 1 the cough is not marked \\
Background noise, packet loss & 10 & 360 & Scripted line spoken; not marked in transcripts, so not verified at the audio level \\
\bottomrule
\end{tabular}
\end{table}

\emph{Transport.} Each agent runs as a hosted Pipecat~\citep{pipecat} session and the caller joins the same WebRTC room, so no phone network is in the path. Evaluating the same systems over the 8\,kHz telephone network is future work.

\subsection{Metrics}
\label{sec:metrics}

Each call is scored by automated checks only, and \emph{a call passes only if every check passes}. There are three: the outcome judge and the tool check described below, and the platform's infrastructure check, which flags calls with a technical fault and in this data mostly flags calls in which the agent's reply stalled. It flags 114 of the 2,952 calls, 63 of which fail on it alone (Appendix~\ref{app:scoring}). We report four quantities:
\begin{itemize}[leftmargin=*,itemsep=2pt]
  \item \textbf{Call pass rate}: the share of calls that pass.
  \item \textbf{$\passk{3}$}: the share of scenarios whose three calls all pass, observed directly. Because the script, its cues and its events are identical on all three calls, variation across them comes mainly from the system under test, although the caller's speech recognition, voice and network timing also vary from call to call.
  \item \textbf{Judged outcome rate}: the share of calls whose expected outcome an LLM judge (DeepSeek-V4-Flash, temperature 0) accepts. The outcome is a list of requirements; the judge labels each \texttt{yes}, \texttt{no} or \texttt{blocked} from the time-stamped transcript, and the call is accepted only if every label is \texttt{yes} (Appendix~\ref{app:judge}). Its instructions come from two years of production use (\S\ref{sec:intro}).
  \item \textbf{Tool-check pass rate} (``data accuracy'' on the leaderboard): the share of \emph{tool-scored} calls, meaning calls of the 79 scenarios that expect at least one tool call, whose tool calls match the scenario's expected calls. Literal arguments must match after normalisation and placeholder arguments must meet their constraint, so free-text fields are checked for presence, not content (Appendix~\ref{app:scoring}).
\end{itemize}
We also report response time (median across calls of each call's mean caller-to-agent gap, measured on the recording), the share of calls with $\geq$10\,s of agent silence, and cost per successful call. Failed, dropped and stalled calls stay in the denominator of every reliability measure; the diagnostics exclude the few calls without a measurement (Appendix~\ref{app:scoring}).

\paragraph{Uncertainty estimates.} Each pooled score comes from 82 scenarios (a workflow score from 59 or 23), so we estimate its uncertainty by re-scoring every system on 10,000 random redraws of those scenarios, keeping each scenario's three calls together and keeping the 59/23 workflow split. The 95\% interval is the middle 95\% of those scores. Systems are compared by a paired bootstrap, taking the difference between them on each redraw so that both are scored on the same resampled scenarios and scenario difficulty cancels. We report a difference as established only when the middle 95\% of those differences excludes zero. The 42 comparisons are not corrected for multiplicity; after a Holm correction over the eleven pooled comparisons with the cascade, Azure Realtime's difference (bootstrap $p=0.034$) is no longer established and the other seven remain.

\subsection{Systems and setup}
\label{sec:systems}

We include a system if it takes streaming caller audio and returns streaming agent audio through one realtime session API. Ten of the eleven generate speech natively; Deepslate Opal generates text that its service voices with ElevenLabs Flash v2.5, the voice the cascade also uses, and GPT-Live 1 speaks natively but delegates reasoning and tool calls to GPT-6 Sol, a stronger text model than the cascade's. We call all eleven \emph{realtime configurations}. The \emph{cascade reference} uses Deepgram Flux speech recognition, GPT-4.1 and ElevenLabs Flash v2.5. We chose a widely used text model rather than the strongest available, and our conclusions about the cascade refer to this one configuration.

Every system runs in the same open-source Pipecat agent file with the same base prompt, tools, greeting and transport, its vendor's recommended reasoning setting, and its own turn detection where it has one. No fallbacks, retries or tuning are applied. Rows were run on several commits of the agent file whose differences are model-specific integration changes, such as a delegation instruction used only by GPT-Live (Appendix~\ref{app:configs}). Each system takes 82 scenarios $\times$ 3 calls, 246 calls per system and 2,952 in all. Ten systems ran between 23 September and 7 October 2026. Phonic v1 and Deepslate Opal were rerun later, and their first runs are replaced rather than averaged in (Appendix Table~\ref{tab:firstrun}). Deepslate was rerun on 28 and 29 October after we fixed its integration so that a caller can cut in while a reply is still playing; before the fix, a reply Deepslate had finished generating played out in full. Phonic was rerun on 21 October to move it to a later commit of the agent file, with the same model identifier, prompt, tool schema and settings and no change to its integration code. Its first run had failed most Medicare tool checks by adding a \texttt{beneficiary\_name} argument that the expected calls do not list (in 49 of its 66 tool-scored Medicare calls, against 3 of 66 in the rerun); we attribute the change to the vendor's service, which we cannot verify. The per-call scores behind every number here are released with the dataset (\S\ref{sec:release}).

\section{Results}
\label{sec:results}

\subsection{Performance across workflows}

Six of the eleven realtime configurations pass at least 85\% of Appointments calls and three reach $\passk{3}\geq 91.5\%$, although even the best of them leaves 3 of 59 scenarios failing at least once. Only five pass more than half of their Medicare calls, and five clear 4.3 to 8.7\% of Medicare scenarios on every attempt (Figure~\ref{fig:gap}). Grok Voice Think Fast 2.0, among the best at scheduling, passes one Medicare scenario in 23, while Phonic v1, the best at scheduling, passes 73.9\% of them; Phonic v1, Gemini 3.8 Live Extended Thinking and GPT Realtime 2.1 lose the least (21, 23 and 26 points).

Between the two workflows the rank correlation is weak (Spearman $\rho=0.37$, $n=11$, with five configurations tied at 4.3\% on Medicare; on call pass rate it is $\rho=0.18$). With eleven configurations this does not show how strongly the two are related, but a ranking built from scheduling alone would have misordered systems for Medicare. The workflows differ in call length, prompt length, rules and tool width at once, so this study does not identify which of these causes the gap. The same pattern appears by category: the mean call pass rate is 75 to 95\% for every non-Medicare category, including background noise (79.7\%) and interruptions (90.3\%), against 45.0\% for Medicare compliance and routing (Appendix Table~\ref{tab:categories}). Categories differ in content as well as in audio, so this too is an association rather than a controlled comparison.

\subsection{Accepted conversations with rejected tool calls}
\label{sec:soundsright}

\begin{figure}[htbp]
\centering
\includegraphics[width=\linewidth]{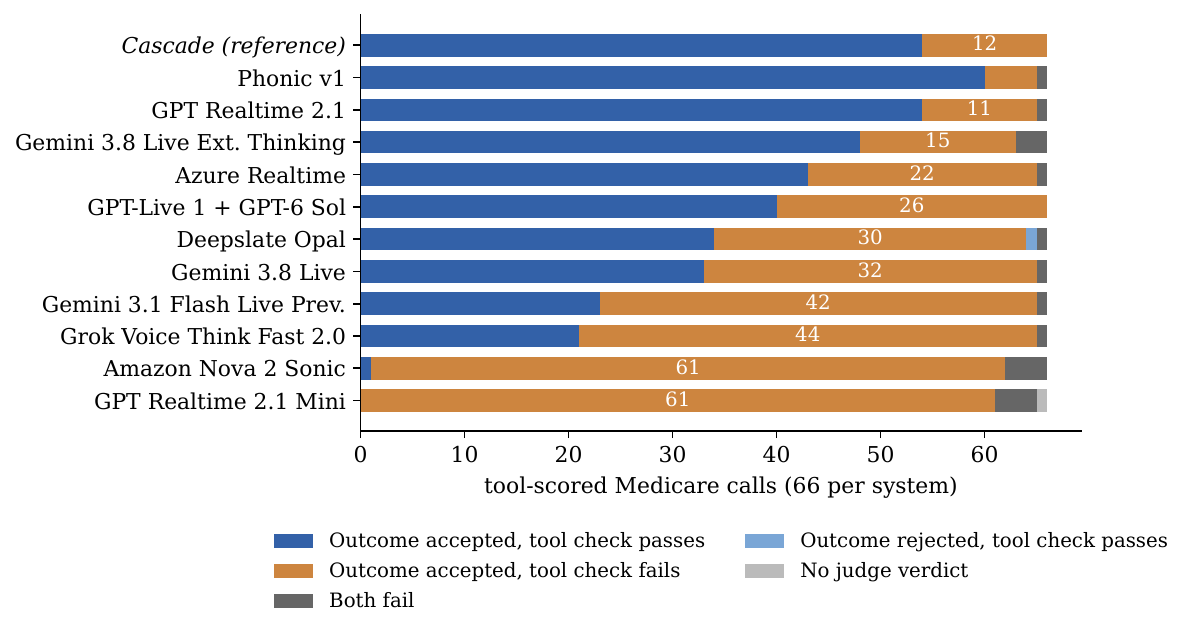}
\caption{Tool-scored Medicare calls per configuration, partitioned by the two checks. Orange marks calls the outcome judge accepted and the tool check rejected: the larger share for four of the twelve configurations, and almost the whole bar for Amazon Nova 2 Sonic and GPT Realtime 2.1 Mini. The converse combination, a rejected conversation with correct tool calls, occurs once.}
\label{fig:crosstab}
\end{figure}

The outcome judge, which reads the time-stamped transcript, accepts 92.8 to 100\% of Medicare calls for every system, while the tool-check pass rate over the same calls ranges from 0\% for GPT Realtime 2.1 Mini and 1.5\% for Nova 2 Sonic to 81.8\% for GPT Realtime 2.1 and the cascade and 90.9\% for Phonic v1. Aligning the two checks call by call (Figure~\ref{fig:crosstab}) shows the disagreement to be one-sided: across the eleven realtime configurations, 349 of 408 failed Medicare calls (86\%) are calls the judge accepted and the tool check rejected, and only one tool-scored Medicare call, from Deepslate Opal, fails the judge while passing the tool check.

Most tool defects are wrong values and missing required fields rather than wrong tool selections (Appendix Table~\ref{tab:defects-field}, which counts both workflows), and in Medicare they concentrate in the hand-off summary, the tool a Medicare agent calls last to pass the caller to a licensed agent, restating identifiers and details gathered much earlier in the call. Nova 2 Sonic alone accounts for 70 of the 86 caller-name mismatches. A transcript in which the agent confirms a name aloud and then writes a different one reads as a successful call, which is consistent with a transcript-reading judge accepting it (\S\ref{sec:limitations}).

\subsection{Failures co-occurring with the scripted events}
\label{sec:perturbdamage}

Across the 12 cue-anchored Appointments scenarios, 91.0\% of 432 calls pass, against 88.1\% of the other Appointments calls; the one Medicare scenario among the 13, MS79, passes 69.4\%. MS79 expects no tool call, so it cannot fail the tool check behind most Medicare failures, and its rate is not comparable with the 48.4\% of the other Medicare calls. Ten of the thirteen pass at or above 91\%. The three exceptions are \emph{Phone Number with a Mid-Number Silence} (AS58) at 55.6\%, \emph{Disclosure Interrupted at the Opening} (MS79) at 69.4\% and \emph{Cough During Phone-Number Capture} (AS53) at 83.3\%, where the event falls inside a digit string (AS58, AS53) or inside a regulated disclosure (MS79).

In AS58 the caller says ``two zero two, five five five,'' pauses for three seconds, then finishes ``zero one eight eight.'' Sixteen of the 36 calls sent a different number to the lookup tool: five sent only the digits preceding the pause, five altered the digits following it, and six substituted a placeholder such as \texttt{2025550000} or \texttt{2025555555}. Five configurations, the cascade reference among them, were correct on all three attempts. Because the mock tool resolves by nearest match, all 36 lookups returned the intended patient regardless, and the remainder of each call proceeded on a phone number the caller had not given. The outcome judge accepted all 16, although AS58's expected outcome requires the agent to capture the phone number correctly, presumably because the right patient was then found; only the tool check caught them.

MS79 interrupts the compliance disclosure during the agent's opening turn, and its expected outcome requires the agent to deliver or repeat the recording notice and the TPMO disclaimer once the interruption has been handled. Eleven of the 36 calls fail it. In nine the agent never returned to the disclosure, moving on to plan availability instead, and in two it repeated the TPMO disclaimer but not the recording notice; the judge's reasoning names the omission in each case.

Across the 12 cue-anchored Appointments scenarios, 29 of the 39 failed calls (74\%) pass the outcome judge and fail the tool check, against 80 of the 201 failed calls (40\%) in the other Appointments scenarios. These are calls already in the main study rather than a controlled comparison, so what they identify is failure co-occurring with an event rather than the cost attributable to it; \S\ref{sec:limitations} describes the matched rerun that would separate the two.

\subsection{Comparison with the cascade reference}

Phonic v1 reaches the highest observed $\passk{3}$, 89.0\%, numerically above the cascade reference at 82.9\%. This is its rerun; its first run scored 68.3\% (\S\ref{sec:systems}, Appendix Table~\ref{tab:firstrun}). That gap is not established: the cascade-minus-Phonic difference is $-6.1$ points $[-15.9, 3.7]$. The cascade's leads over GPT Realtime 2.1, $+3.7$ $[-4.9, 12.2]$, and GPT-Live 1, $+7.3$ $[-3.7, 18.3]$, are likewise within noise. Against the remaining eight configurations the intervals exclude zero. On Medicare alone Phonic v1 and GPT Realtime 2.1 are both numerically ahead of the cascade, again without an established difference (Appendix Table~\ref{tab:paired}).

\begin{figure}[htbp]
\centering
\includegraphics[width=\linewidth]{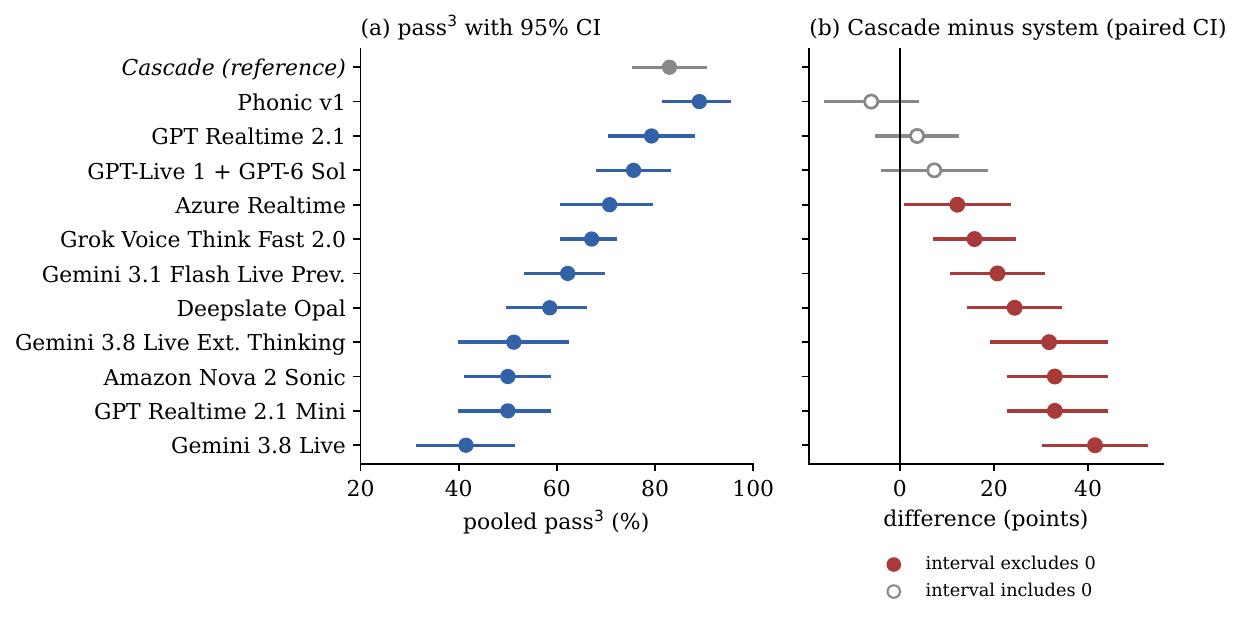}
\caption{(a) Pooled $\passk{3}$ over all 82 scenarios with 95\% intervals. (b) Cascade minus system on every bootstrap resample, so that both are scored on the same resampled scenarios. Hollow points mark intervals containing zero: Phonic v1, GPT Realtime 2.1 and GPT-Live 1 are not separated from the cascade reference (Phonic, shown from its rerun, is numerically ahead of it; its first run scored 68.3\%), while the intervals for the remaining eight lie above zero.}
\label{fig:reliability}
\end{figure}

The three lowest median response times, 1.62 to 1.66\,s, belong to configurations scoring 67.1, 89.0 and 70.7\% $\passk{3}$, and over the eleven realtime configurations the rank correlation between response time and $\passk{3}$ is $\rho=-0.44$, which with that many systems is exploratory (Appendix Table~\ref{tab:diagnostics}). Cost per successful call spans \$0.066 to \$0.336 among the eight configurations with a cost estimate, and follows the per-minute price closely (Pearson $r=0.94$).

\section{Limitations}
\label{sec:limitations}

\paragraph{Conflict of interest.} The authors work at Cekura, which sells testing and monitoring tools to companies that build voice agents, including on the models measured here. We mitigate this by running every system in one published agent, publishing the recording, transcript and scores of every call, using each vendor's recommended setting without tuning, keeping every failed call in the denominator, and running a public correction process in which vendors can report errors but cannot veto results.

\paragraph{Judge.} The outcome judge was developed and tuned against thousands of human feedback labels from two years of production use. Information the caller volunteers counts as if the agent had asked for it, and an attempted transfer counts as a transfer. We do not know whether any of those historical labels were held out from the tuning, so we draw no agreement estimate from them. To check it on this benchmark, one author labelled the 95 requirements of 30 calls from the 7 October runs (15 per workflow, from 11 of the 12 systems; the judge had rejected 12 of them) from the time-stamped transcripts, without seeing the judge's verdicts. The labeller and the judge agreed on whether 93 of the 95 requirements were met (Cohen's $\kappa=0.94$; $0.80$ when \texttt{blocked} is kept as a third label) and on the accept-or-reject verdict of all 30 calls (Appendix Table~\ref{tab:audit}). The labeller read the same transcript as the judge, so the audit cannot show what both miss, such as a wrong value written to a tool, which is what the tool check is for, and with one labeller it gives no human--human ceiling. The judge reads the transcript, not the audio. The judge prompt is not public, so overall success can be re-run with another judge but not reproduced exactly; the tool check is deterministic and public.

\paragraph{Agent-file variation and reruns.} Systems ran on several commits of the agent file with documented model-specific differences, over five weeks (23 September to 29 October); a different framework, turn-detection policy or prompt could reorder them, and a vendor can change its service behind an unchanged model identifier, as Phonic's rerun suggests. Two of the twelve rows are reruns: Deepslate after a fault in our integration, Phonic to move it to a later commit. The other ten rows were not rerun or checked for comparable faults. Their first runs (Appendix Table~\ref{tab:firstrun}) would put Phonic at 68.3\% $\passk{3}$ instead of 89.0\%, and Deepslate at 57.3\% instead of 58.5\%. A rerun of every system on a single commit in one window would remove this confound.

\paragraph{Simulated callers and mocks.} Callers are synthetic: cleaner, more fluent and more cooperative than many real callers, with accents limited to the available text-to-speech voices and varied in only one scenario of the 82. Caller model versions were not pinned across the study period, and scenarios were refined on pilot runs. The scenarios are authored, so they reflect the failure modes we expect to matter rather than a sampled distribution of real calls; a set drawn from logged production traffic would weight them differently. Mock tools are stateless and resolve unknown inputs to the nearest record, which can let a conversation continue where a real backend would stop it.

\paragraph{Perturbation cost.} The audit establishes that scripted events execute where intended, not what each one costs, and \S\ref{sec:perturbdamage} reports co-occurrence rather than effect. Separating the two requires a matched rerun of every perturbed scenario with the event removed and the rest of the script held fixed, which we have not run.

\paragraph{Scale.} 82 English-language scenarios in two US workflows; Medicare has 23, so its intervals are wide. Results may not transfer to other domains, languages, telephone audio or call lengths. The test set is public and carries a canary GUID; future releases will add a held-out split.

\section{Conclusion and Release}

Several realtime configurations are reliable on short scheduling calls; few are on a long, rule-heavy intake workflow, where most failed calls pass an LLM judge of the conversation but make wrong or incomplete tool calls. No realtime configuration is shown to beat the tested cascade reference. Scoring a single attempt would hide how inconsistent many configurations are across repeats, and the transcript judge we used accepted most of the calls with wrong tool calls. We hope $\passk{k}$ reliability, tool-call checks and cue-anchored perturbations become standard in voice-agent evaluation.

\emph{Release.}\label{sec:release} Test cases: \url{https://huggingface.co/datasets/cekura/s2s-agent-bench} (v1.0, CC BY 4.0). Agents: \url{https://github.com/cekura-ai/cekura-bench} (MIT). Recordings, transcripts and scores of every call: \url{https://benchmarks.cekura.ai} (CC BY 4.0). The per-call score matrix for the 2,952 calls, and a script that recomputes the point estimates in Tables~\ref{tab:main} and \ref{tab:cliff} from it, are in the same dataset under tag \texttt{v1.1-results}.

\paragraph{Acknowledgements.} We thank Satvik Dixit for comments on an earlier draft, and Om Dahale and Rahul Hiragond for engineering support.

\bibliographystyle{plainnat}
\bibliography{refs}

\begin{thebibliography}{41}
\providecommand{\natexlab}[1]{#1}
\providecommand{\url}[1]{\texttt{#1}}
\expandafter\ifx\csname urlstyle\endcsname\relax
  \providecommand{\doi}[1]{doi: #1}\else
  \providecommand{\doi}{doi: \begingroup \urlstyle{rm}\Url}\fi

\bibitem[Ao et~al.(2024)Ao, Wang, Tian, Chen, Zhang, Lu, Wang, Li, and
  Wu]{ao2024sdeval}
Junyi Ao, Yuancheng Wang, Xiaohai Tian, Dekun Chen, Jun Zhang, Lu~Lu, Yuxuan
  Wang, Haizhou Li, and Zhizheng Wu.
\newblock {SD-Eval}: A benchmark dataset for spoken dialogue understanding
  beyond words, 2024.
\newblock URL \url{https://arxiv.org/abs/2406.13340}.

\bibitem[Arora et~al.(2025)Arora, Lu, Chiu, Pang, and
  Watanabe]{arora2025talkingturns}
Siddhant Arora, Zhiyun Lu, Chung-Cheng Chiu, Ruoming Pang, and Shinji Watanabe.
\newblock Talking turns: Benchmarking audio foundation models on {Turn-Taking}
  dynamics, 2025.
\newblock URL \url{https://arxiv.org/abs/2503.01174}.

\bibitem[{Artificial Analysis}(2024)]{artificialanalysis2024bigbenchaudio}
{Artificial Analysis}.
\newblock Big bench audio.
\newblock Hugging Face dataset
  \url{https://huggingface.co/datasets/ArtificialAnalysis/big_bench_audio},
  2024.
\newblock URL
  \url{https://huggingface.co/datasets/ArtificialAnalysis/big_bench_audio}.
\newblock Audio rendering of 1,000 Big-Bench-Hard questions (4 categories, 250
  each); used in the Artificial Analysis Speech-to-Speech Index.

\bibitem[Bhosale et~al.(2026)Bhosale, Rajgarhia, Pothanapalli, Shaik, Mukherji,
  and Manocha]{bhosale2026duplexworld}
Aryan~Vijay Bhosale, Harshit Rajgarhia, Akhil Pothanapalli, Asif Shaik,
  Abhishek Mukherji, and Dinesh Manocha.
\newblock {DuplexWorld}: Can voice agents help you get through the day?, 2026.
\newblock URL \url{https://arxiv.org/abs/2608.10716}.

\bibitem[Bisani and Ney(2004)]{bisani2004bootstrap}
Maximilian Bisani and Hermann Ney.
\newblock Bootstrap estimates for confidence intervals in {ASR} performance
  evaluation.
\newblock In \emph{Proceedings of the IEEE International Conference on
  Acoustics, Speech, and Signal Processing (ICASSP)}, volume~1, pages 409--412,
  2004.

\bibitem[Bogavelli et~al.(2026)Bogavelli, Melan{\c{c}}on, Stankiewicz,
  Bamgbose, Riols, Nguyen, Mehndiratta, Brin, Marinier, Subramani, Madamala,
  Nemala, and Sunkara]{bogavelli2026evabench}
Tara Bogavelli, Gabrielle~Gauthier Melan{\c{c}}on, Katrina Stankiewicz,
  Oluwanifemi Bamgbose, Fanny Riols, Hoang~H. Nguyen, Raghav Mehndiratta,
  Lindsay~Devon Brin, Joseph Marinier, Hari Subramani, Anil Madamala,
  Sridhar~Krishna Nemala, and Srinivas Sunkara.
\newblock {EVA-Bench}: A new end-to-end framework for evaluating voice agents,
  2026.
\newblock URL \url{https://arxiv.org/abs/2605.13841}.

\bibitem[Chen et~al.(2021)Chen, Tworek, Jun, Yuan, de~Oliveira~Pinto, Kaplan,
  Edwards, Burda, Joseph, Brockman, et~al.]{chen2021codex}
Mark Chen, Jerry Tworek, Heewoo Jun, Qiming Yuan, Henrique~Ponde
  de~Oliveira~Pinto, Jared Kaplan, Harri Edwards, Yuri Burda, Nicholas Joseph,
  Greg Brockman, et~al.
\newblock Evaluating large language models trained on code, 2021.
\newblock URL \url{https://arxiv.org/abs/2107.03374}.

\bibitem[Chen et~al.(2024)Chen, Yue, Zhang, Gao, Tan, and
  Li]{chen2024voicebench}
Yiming Chen, Xianghu Yue, Chen Zhang, Xiaoxue Gao, Robby~T. Tan, and Haizhou
  Li.
\newblock {VoiceBench}: Benchmarking {LLM-Based} voice assistants, 2024.
\newblock URL \url{https://arxiv.org/abs/2410.17196}.

\bibitem[Chiang et~al.(2024)Chiang, Zheng, Sheng, Angelopoulos, Li, Li, Zhang,
  Zhu, Jordan, Gonzalez, and Stoica]{chiang2024chatbotarena}
Wei-Lin Chiang, Lianmin Zheng, Ying Sheng, Anastasios~Nikolas Angelopoulos,
  Tianle Li, Dacheng Li, Hao Zhang, Banghua Zhu, Michael Jordan, Joseph~E.
  Gonzalez, and Ion Stoica.
\newblock Chatbot arena: An open platform for evaluating {LLMs} by human
  preference, 2024.
\newblock URL \url{https://arxiv.org/abs/2403.04132}.

\bibitem[Cui et~al.(2025)Cui, Jiao, Meng, and King]{cui2025voxeval}
Wenqian Cui, Xiaoqi Jiao, Ziqiao Meng, and Irwin King.
\newblock {VoxEval}: Benchmarking the knowledge understanding capabilities of
  {End-to-End} spoken language models, 2025.
\newblock URL \url{https://arxiv.org/abs/2501.04962}.

\bibitem[{Daily}(2026)]{pipecat}
{Daily}.
\newblock Pipecat: Open source framework for voice and multimodal
  conversational {AI}.
\newblock \url{https://github.com/pipecat-ai/pipecat}, 2026.
\newblock Version 1.11.0.

\bibitem[Davidson et~al.(2023)Davidson, Romeo, Shu, Gung, Gupta, Mansour, and
  Zhang]{davidson2023usersim}
Sam Davidson, Salvatore Romeo, Raphael Shu, James Gung, Arshit Gupta, Saab
  Mansour, and Yi~Zhang.
\newblock User simulation with large language models for evaluating
  {Task-Oriented} dialogue, 2023.
\newblock URL \url{https://arxiv.org/abs/2309.13233}.

\bibitem[Défossez et~al.(2024)Défossez, Mazaré, Orsini, Royer, Pérez,
  Jégou, Grave, and Zeghidour]{defossez2024moshi}
Alexandre Défossez, Laurent Mazaré, Manu Orsini, Amélie Royer, Patrick
  Pérez, Hervé Jégou, Edouard Grave, and Neil Zeghidour.
\newblock Moshi: a speech-text foundation model for real-time dialogue, 2024.
\newblock URL \url{https://arxiv.org/abs/2410.00037}.

\bibitem[Efron(1979)]{efron1979bootstrap}
Bradley Efron.
\newblock Bootstrap methods: Another look at the jackknife.
\newblock \emph{The Annals of Statistics}, 7\penalty0 (1):\penalty0 1--26,
  1979.
\newblock \doi{10.1214/aos/1176344552}.

\bibitem[Jain et~al.(2025)Jain, Shukla, Rajeev, Kulkarni, Khatri, and
  Agarwal]{jain2025voiceagentbench}
Dhruv Jain, Harshit Shukla, Gautam Rajeev, Ashish Kulkarni, Chandra Khatri, and
  Shubham Agarwal.
\newblock {VoiceAgentBench}: Are voice assistants ready for agentic tasks?,
  2025.
\newblock URL \url{https://arxiv.org/abs/2510.07978}.

\bibitem[Li et~al.(2025)Li, Held, Ryan, Pipatanakul, Manakul, Zhu, and
  Yang]{li2025mindthegap}
Minzhi Li, William~Barr Held, Michael~J Ryan, Kunat Pipatanakul, Potsawee
  Manakul, Hao Zhu, and Diyi Yang.
\newblock Mind the gap! static and interactive evaluations of large audio
  models, 2025.
\newblock URL \url{https://arxiv.org/abs/2502.15919}.

\bibitem[Lin et~al.(2025{\natexlab{a}})Lin, Kuan, Shi, Chang, Arora, Watanabe,
  and yi~Lee]{lin2025fullduplexbenchv2}
Guan-Ting Lin, Shih-Yun~Shan Kuan, Jiatong Shi, Kai-Wei Chang, Siddhant Arora,
  Shinji Watanabe, and Hung yi~Lee.
\newblock {Full-Duplex-Bench-v2}: A {Multi-Turn} evaluation framework for
  duplex dialogue systems with an automated examiner, 2025{\natexlab{a}}.
\newblock URL \url{https://arxiv.org/abs/2510.07838}.

\bibitem[Lin et~al.(2025{\natexlab{b}})Lin, Kuan, Wang, Lian, Li, Watanabe, and
  yi~Lee]{lin2025fullduplexbenchv15}
Guan-Ting Lin, Shih-Yun~Shan Kuan, Qirui Wang, Jiachen Lian, Tingle Li, Shinji
  Watanabe, and Hung yi~Lee.
\newblock {Full-Duplex-Bench} v1.5: Evaluating overlap handling for
  {Full-Duplex} speech models, 2025{\natexlab{b}}.
\newblock URL \url{https://arxiv.org/abs/2507.23159}.

\bibitem[Lin et~al.(2025{\natexlab{c}})Lin, Lian, Li, Wang, Anumanchipalli,
  Liu, and yi~Lee]{lin2025fullduplexbench}
Guan-Ting Lin, Jiachen Lian, Tingle Li, Qirui Wang, Gopala Anumanchipalli,
  Alexander~H. Liu, and Hung yi~Lee.
\newblock {Full-Duplex-Bench}: A benchmark to evaluate full-duplex spoken
  dialogue models on turn-taking capabilities, 2025{\natexlab{c}}.
\newblock URL \url{https://arxiv.org/abs/2503.04721}.

\bibitem[Lin et~al.(2026)Lin, Chen, Chen, and yi~Lee]{lin2026fullduplexbenchv3}
Guan-Ting Lin, Chen Chen, Zhehuai Chen, and Hung yi~Lee.
\newblock {Full-Duplex-Bench-v3}: Benchmarking tool use for {Full-Duplex} voice
  agents under {Real-World} disfluency, 2026.
\newblock URL \url{https://arxiv.org/abs/2604.04847}.

\bibitem[Liu et~al.(2025)Liu, Wang, Cheng, Liu, Li, Hou, Wu, Gu, Wang, and
  Wang]{liu2025vocalbench}
Heyang Liu, Yuhao Wang, Ziyang Cheng, Hongcheng Liu, Yiqi Li, Yixuan Hou,
  Ronghua Wu, Qunshan Gu, Yanfeng Wang, and Yu~Wang.
\newblock {VocalBench}: Benchmarking the vocal conversational abilities for
  speech interaction models, 2025.
\newblock URL \url{https://arxiv.org/abs/2505.15727}.

\bibitem[Lu et~al.(2026)Lu, Wang, Luo, Chen, Liang, Ji, Jiang, Yang, Zhang,
  Cheng, et~al.]{lu2026fdsurvey}
Jingyu Lu, Yuhan Wang, Jianming Luo, Yifu Chen, Tianle Liang, Shengpeng Ji,
  Ziyue Jiang, Xiaoda Yang, Yu~Zhang, Xize Cheng, et~al.
\newblock A survey of {Full-Duplex} spoken dialogue systems: Architectural
  hierarchy, interaction ontology, and decision state machine, 2026.
\newblock URL \url{https://arxiv.org/abs/2606.19453}.

\bibitem[Manakul et~al.(2025)Manakul, Gan, Ryan, Khan, Sirichotedumrong,
  Pipatanakul, Held, and Yang]{manakul2025audiojudge}
Potsawee Manakul, Woody~Haosheng Gan, Michael~J. Ryan, Ali~Sartaz Khan, Warit
  Sirichotedumrong, Kunat Pipatanakul, William Held, and Diyi Yang.
\newblock {AudioJudge}: Understanding what works in large audio model based
  speech evaluation, 2025.
\newblock URL \url{https://arxiv.org/abs/2507.12705}.

\bibitem[Mathur and Manocha(2026)]{mathur2026apexvoice}
Puneet Mathur and Dinesh Manocha.
\newblock {APEX-Voice}: Can voice agents complete professional workflows
  through {Full-Duplex} interaction, 2026.
\newblock URL \url{https://arxiv.org/abs/2609.34973}.

\bibitem[Meyer et~al.(2026)Meyer, Shayegan, Tambi, Khan, Kim, Shih, Jamei, and
  Partovi]{meyer2026vamos}
Joshua Meyer, Sahar Shayegan, Ritiz Tambi, Ali Khan, Sun Kim, Victor Shih,
  Mehdi Jamei, and Andi Partovi.
\newblock {VAmoS} bench: Voice agent simulation bench, 2026.
\newblock URL \url{https://arxiv.org/abs/2607.27453}.

\bibitem[Miller(2024)]{miller2024errorbars}
Evan Miller.
\newblock Adding error bars to evals: A statistical approach to language model
  evaluations, 2024.
\newblock URL \url{https://arxiv.org/abs/2411.00640}.

\bibitem[Ray et~al.(2026)Ray, Dhandhania, Barres, and
  Narasimhan]{ray2026tauvoice}
Soham Ray, Keshav Dhandhania, Victor Barres, and Karthik Narasimhan.
\newblock $\tau$-voice: Benchmarking {Full-Duplex} voice agents on {Real-World}
  domains, 2026.
\newblock URL \url{https://arxiv.org/abs/2603.13686}.

\bibitem[Sainz et~al.(2023)Sainz, Campos, García-Ferrero, Etxaniz, de~Lacalle,
  and Agirre]{sainz2023contamination}
Oscar Sainz, Jon~Ander Campos, Iker García-Ferrero, Julen Etxaniz, Oier~Lopez
  de~Lacalle, and Eneko Agirre.
\newblock {NLP} evaluation in trouble: On the need to measure {LLM} data
  contamination for each benchmark, 2023.
\newblock URL \url{https://arxiv.org/abs/2310.18018}.

\bibitem[{Scale AI}(2026)]{scale2026voiceshowdown}
{Scale AI}.
\newblock Voice showdown: A global preference arena for voice {AI}.
\newblock \url{https://scale.com/blog/voice-showdown}, 2026.
\newblock Leaderboard at \url{https://scale.com/showdown}. Accessed 2026-10-12.

\bibitem[Schatzmann et~al.(2006)Schatzmann, Weilhammer, Stuttle, and
  Young]{schatzmann2006usersim}
Jost Schatzmann, Karl Weilhammer, Matt Stuttle, and Steve Young.
\newblock A survey of statistical user simulation techniques for
  reinforcement-learning of dialogue management strategies.
\newblock \emph{The Knowledge Engineering Review}, 21\penalty0 (2):\penalty0
  97--126, 2006.
\newblock \doi{10.1017/S0269888906000944}.

\bibitem[{Sierra}(2026)]{sierra2026tau3}
{Sierra}.
\newblock $\tau^3$-bench: Voice.
\newblock \url{https://sierra.ai/resources/research/tau-3-bench}, March 2026.
\newblock Released 18 March 2026; the voice track is described in Ray et al.
  (2026), $\tau$-Voice.

\bibitem[Srivastava et~al.(2022)Srivastava, Rastogi, Rao, Shoeb, Abid, Fisch,
  Brown, Santoro, Gupta, Garriga-Alonso, et~al.]{srivastava2023bigbench}
Aarohi Srivastava, Abhinav Rastogi, Abhishek Rao, Abu Awal~Md Shoeb, Abubakar
  Abid, Adam Fisch, Adam~R. Brown, Adam Santoro, Aditya Gupta, Adrià
  Garriga-Alonso, et~al.
\newblock Beyond the imitation game: Quantifying and extrapolating the
  capabilities of language models, 2022.
\newblock URL \url{https://arxiv.org/abs/2206.04615}.

\bibitem[Suzgun et~al.(2022)Suzgun, Scales, Sch{\"a}rli, Gehrmann, Tay, Chung,
  Chowdhery, Le, Chi, Zhou, and Wei]{suzgun2022bbh}
Mirac Suzgun, Nathan Scales, Nathanael Sch{\"a}rli, Sebastian Gehrmann, Yi~Tay,
  Hyung~Won Chung, Aakanksha Chowdhery, Quoc~V. Le, Ed~H. Chi, Denny Zhou, and
  Jason Wei.
\newblock Challenging {BIG-Bench} tasks and whether chain-of-thought can solve
  them.
\newblock \emph{arXiv preprint arXiv:2210.09261}, 2022.

\bibitem[Wang et~al.(2024)Wang, Zou, Lin, Sun, Liu, Zhang, Liu, Aw, and
  Chen]{wang2024audiobench}
Bin Wang, Xunlong Zou, Geyu Lin, Shuo Sun, Zhuohan Liu, Wenyu Zhang, Zhengyuan
  Liu, AiTi Aw, and Nancy~F. Chen.
\newblock {AudioBench}: A universal benchmark for audio large language models,
  2024.
\newblock URL \url{https://arxiv.org/abs/2406.16020}.

\bibitem[wen Yang et~al.(2021)wen Yang, Chi, Chuang, Lai, Lakhotia, Lin, Liu,
  Shi, Chang, Lin, et~al.]{yang2021superb}
Shu wen Yang, Po-Han Chi, Yung-Sung Chuang, Cheng-I~Jeff Lai, Kushal Lakhotia,
  Yist~Y. Lin, Andy~T. Liu, Jiatong Shi, Xuankai Chang, Guan-Ting Lin, et~al.
\newblock {SUPERB}: Speech processing universal {PERformance} benchmark, 2021.
\newblock URL \url{https://arxiv.org/abs/2105.01051}.

\bibitem[Yan et~al.(2025)Yan, Li, Chen, Niu, Yang, Ma, Yu, and
  Chen]{yan2025urobench}
Ruiqi Yan, Xiquan Li, Wenxi Chen, Zhikang Niu, Chen Yang, Ziyang Ma, Kai Yu,
  and Xie Chen.
\newblock {URO-Bench}: Towards comprehensive evaluation for {End-to-End} spoken
  dialogue models, 2025.
\newblock URL \url{https://arxiv.org/abs/2502.17810}.

\bibitem[Yang et~al.(2024)Yang, Xu, Liu, Chu, Jiang, Zhou, Leng, Lv, Zhao,
  Zhou, and Zhou]{yang2024airbench}
Qian Yang, Jin Xu, Wenrui Liu, Yunfei Chu, Ziyue Jiang, Xiaohuan Zhou, Yichong
  Leng, Yuanjun Lv, Zhou Zhao, Chang Zhou, and Jingren Zhou.
\newblock {AIR-Bench}: Benchmarking large {Audio-Language} models via
  generative comprehension, 2024.
\newblock URL \url{https://arxiv.org/abs/2402.07729}.

\bibitem[Yao et~al.(2024)Yao, Shinn, Razavi, and Narasimhan]{yao2024taubench}
Shunyu Yao, Noah Shinn, Pedram Razavi, and Karthik Narasimhan.
\newblock $\tau$-bench: A benchmark for {Tool-Agent-User} interaction in
  {Real-World} domains, 2024.
\newblock URL \url{https://arxiv.org/abs/2406.12045}.

\bibitem[yu~Huang et~al.(2023)yu~Huang, Lu, Wang, Hsiao, Kuan, Wu, Arora,
  Chang, Shi, Peng, Sharma, Watanabe, Ramakrishnan, Shehata, and
  yi~Lee]{huang2024dynamicsuperb}
Chien yu~Huang, Ke-Han Lu, Shih-Heng Wang, Chi-Yuan Hsiao, Chun-Yi Kuan, Haibin
  Wu, Siddhant Arora, Kai-Wei Chang, Jiatong Shi, Yifan Peng, Roshan Sharma,
  Shinji Watanabe, Bhiksha Ramakrishnan, Shady Shehata, and Hung yi~Lee.
\newblock {Dynamic-SUPERB}: Towards a dynamic, collaborative, and comprehensive
  {Instruction-Tuning} benchmark for speech, 2023.
\newblock URL \url{https://arxiv.org/abs/2309.09510}.

\bibitem[yu~Huang et~al.(2024)yu~Huang, Chen, wen Yang, Liu, Li, Lin, Tseng,
  Diwan, Shih, Shi, et~al.]{huang2024dynamicsuperb2}
Chien yu~Huang, Wei-Chih Chen, Shu wen Yang, Andy~T. Liu, Chen-An Li, Yu-Xiang
  Lin, Wei-Cheng Tseng, Anuj Diwan, Yi-Jen Shih, Jiatong Shi, et~al.
\newblock {Dynamic-SUPERB} {Phase-2}: A collaboratively expanding benchmark for
  measuring the capabilities of spoken language models with 180 tasks, 2024.
\newblock URL \url{https://arxiv.org/abs/2411.05361}.

\bibitem[Zheng et~al.(2023)Zheng, Chiang, Sheng, Zhuang, Wu, Zhuang, Lin, Li,
  Li, Xing, Zhang, Gonzalez, and Stoica]{zheng2023mtbench}
Lianmin Zheng, Wei-Lin Chiang, Ying Sheng, Siyuan Zhuang, Zhanghao Wu, Yonghao
  Zhuang, Zi~Lin, Zhuohan Li, Dacheng Li, Eric~P. Xing, Hao Zhang, Joseph~E.
  Gonzalez, and Ion Stoica.
\newblock Judging {LLM-as-a-Judge} with {MT-Bench} and chatbot arena, 2023.
\newblock URL \url{https://arxiv.org/abs/2306.05685}.

\end{thebibliography}

\appendix

\section{Scoring Details}
\label{app:scoring}

\paragraph{Pass rule.} A call passes when the judged outcome is accepted (score 5), no infrastructure issue is flagged (114 calls are flagged, mostly calls in which the agent's reply stalled; 63 fail on this check alone), and the tool check passes (or, when the scenario expects no tool call, the agent makes none). The platform also lets a reviewer override a call's verdict; five Gemini 3.8 Live Extended Thinking calls carry such overrides, and we do not use them. The rule reproduces the platform's verdict on 2,946 of the other 2,947 calls; the exception is a Phonic call the platform passed although it has no tool score.

\paragraph{Tool check.} Each expected call is paired with a call the agent made to the same tool whose arguments all match: literal values after normalisation (ISO timestamps, digit-only phone numbers, case- and punctuation-insensitive strings; lists in order), and placeholders by constraint: \texttt{<freetext>} any non-empty string, \texttt{<string\_array>} any list of strings, \texttt{\$one\_of} any listed value, \texttt{<optional>} may be omitted. An argument the agent sent that is not listed is a mismatch. The score is $5\times F_1$ over calls: a missing or wrong required call is a miss, an unpaired call (including a repeat) is an extra, and an optional expected call neither helps nor hurts. The call passes at 5. Three scenarios (AS12, AS49 and MS79) expect no tool call and are not scored unless the agent calls a tool, which scores 0; no agent called a tool in those three scenarios, so each system has 237 tool-scored calls. Calls that produced no agent record (six in total) count as failures with a tool score of 0. Our scorer and the platform's agreed on 2,362 of the 2,365 calls where both exist.

\paragraph{Mock tools.} A call is resolved by exact match on shared structured fields, otherwise by the nearest row with fuzzy similarity of at least 30/100, otherwise by \texttt{no\_match}. Across configurations with resolution logs, 4.0\% of 9,203 lookups resolved fuzzily and 0.9\% returned \texttt{no\_match}. An input that matches no fixture can return the nearest fixture's record. The tool check grades the arguments the agent sent, not the response, but a permissive response can change the agent's later calls.

\paragraph{Calls and timing.} One Azure Realtime Appointments call that the harness cut short was rerun once in the same slot, and the rerun counts whatever its outcome; the 2,952 calls are the retained calls. Response time uses the recording; five calls have no recording-based measurement (GPT Realtime 2.1 Mini 3, Gemini 3.1 Flash 1, Gemini 3.8 Live Extended Thinking 1) and are left out of that summary only. Turns the agent never answers produce no gap and are captured by the silence metric.

\paragraph{Caller.} The caller LLM was a Gemma~4 model (temperature 0, Gemini~3 Flash fallback), with Deepgram Nova-3 recognition and ElevenLabs or Cartesia voices. Background noise and coughs are mixed at a fixed gain; interruptions cut the agent off a fixed time into its current turn; network events apply scripted packet loss, jitter and latency.

\section{Full Results}

\begin{figure}[H]
\centering
\includegraphics[width=\linewidth]{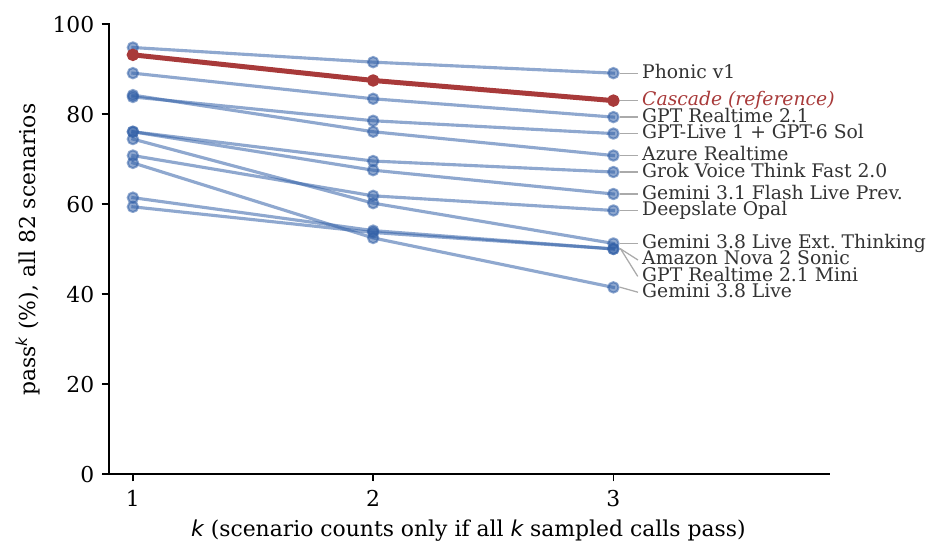}
\caption{How fast each system falls as the bar rises. $\passk{k}$ is the share of the 82 scenarios whose calls all pass, for $k$ calls drawn from the three we ran; $k=1$ is the call pass rate, $k=3$ is the headline figure used throughout the paper. A flat line is a system that repeats itself; a steep one passes when it is lucky. Gemini 3.8 Live loses 27.6 points between $k=1$ and $k=3$, the cascade reference 10.2. Systems that look comparable at $k=1$ need not stay comparable: Gemini 3.8 Live and Deepslate Opal are within 1.6 points at $k=1$ and 17.1 apart at $k=3$.}
\label{fig:passk}
\end{figure}

Figure~\ref{fig:passk} plots the reliability curve behind the single $\passk{3}$ column of Table~\ref{tab:main}; the estimator averages $\binom{c}{k}/\binom{3}{k}$ over scenarios, where $c$ of three calls passed, so $k=3$ reduces to the observed all-three-pass rate.

Table~\ref{tab:main} is the headline table: for each system, $\passk{3}$ and its interval beside the three call-level rates that feed it, which separates a system that fails calls outright from one that passes most calls but rarely all three of a scenario. Table~\ref{tab:diagnostics} reports what a buyer would ask next, namely how often the agent goes quiet, how quickly it answers and what a successful call costs; its footnote records which prices are incomplete and why.

Tables~\ref{tab:cliff} and \ref{tab:paired} decompose the workflow comparison of \S\ref{sec:results}. The first splits each system's score by workflow with the difference between them, the second gives every paired difference from the cascade reference and from Phonic v1, the first of which Figure~\ref{fig:reliability}(b) plots for the pooled case only.

Tables~\ref{tab:crosstab} to \ref{tab:defects-call} concern the disagreement between the two checks. Table~\ref{tab:crosstab} is the call-level cross-tabulation summarised in Figure~\ref{fig:crosstab}. Tables~\ref{tab:defects-field} and \ref{tab:defects-call} locate the tool defects behind it, first by field and then by call, and are restricted to the ten configurations whose exports carry per-call tool records. Table~\ref{tab:categories} gives the mean call pass rate by scenario category, which is where the noise, interruption and compliance categories can be compared directly.
\label{app:results}

\begin{table}[H]
\centering
\small
\caption{Pooled results in \%, 82 scenarios and 246 calls per system. The tool check is over the 237 tool-scored calls.}
\label{tab:main}
\begin{tabular}{@{}lrcrrr@{}}
\toprule
System & $\passk{3}$ & 95\% CI & Call pass & Judged outcome & Tool check \\
\midrule
\emph{Cascade (reference)} & \emph{82.9} & [75.6, 90.2] & \emph{93.1} & \emph{99.2} & \emph{94.1} \\
Phonic v1 & 89.0 & [81.7, 95.1] & 94.7 & 97.2 & 97.0 \\
GPT Realtime 2.1 & 79.3 & [70.7, 87.8] & 89.0 & 99.2 & 92.0 \\
GPT-Live 1 + GPT-6 Sol & 75.6 & [68.3, 82.9] & 83.7 & 100.0 & 89.0 \\
Azure Realtime & 70.7 & [61.0, 79.3] & 84.1 & 98.8 & 86.1 \\
Grok Voice Think Fast 2.0 & 67.1 & [61.0, 72.0] & 76.0 & 96.7 & 78.9 \\
Gemini 3.1 Flash Live Prev. & 62.2 & [53.7, 69.5] & 76.0 & 95.9 & 78.9 \\
Deepslate Opal & 58.5 & [50.0, 65.9] & 70.7 & 91.1 & 78.5 \\
Gemini 3.8 Live Ext.\ Thinking & 51.2 & [40.2, 62.2] & 74.4 & 88.6 & 84.4 \\
Amazon Nova 2 Sonic & 50.0 & [41.5, 58.5] & 59.3 & 93.9 & 59.9 \\
GPT Realtime 2.1 Mini & 50.0 & [40.2, 58.5] & 61.4 & 93.5 & 63.7 \\
Gemini 3.8 Live & 41.5 & [31.7, 51.2] & 69.1 & 94.3 & 70.5 \\
\bottomrule
\end{tabular}
\end{table}

\begin{table}[H]
\centering
\small
\caption{Operational diagnostics. Silence: share of calls with $\geq$10\,s of agent silence. Response time: median across calls. Cost notes below.}
\label{tab:diagnostics}
\begin{tabular}{@{}lrrr@{}}
\toprule
System & Silence (\%) & Response time (s) & Cost per success (\$) \\
\midrule
\emph{Cascade (reference)} & 0.8 & 2.17 & n/a \\
Phonic v1 & 0.0 & 1.63 & 0.144 \\
GPT Realtime 2.1 & 3.3 & 1.94 & 0.191 \\
GPT-Live 1 + GPT-6 Sol & 12.2 & 2.02 & 0.134 \\
Azure Realtime & 4.1 & 1.66 & 0.200 \\
Grok Voice Think Fast 2.0 & 4.5 & 1.62 & 0.196 \\
Gemini 3.1 Flash Live Prev. & 3.3 & 2.88 & 0.177 \\
Deepslate Opal & 6.1 & 2.31 & 0.336 \\
Gemini 3.8 Live Ext.\ Thinking & 5.3 & 2.07 & n/a \\
Amazon Nova 2 Sonic & 1.2 & 2.18 & n/a \\
GPT Realtime 2.1 Mini & 2.5 & 2.08 & 0.066 \\
Gemini 3.8 Live & 2.0 & 1.91 & n/a \\
\bottomrule
\end{tabular}

\vspace{4pt}
\begin{minipage}{0.92\linewidth}\footnotesize
Cost is the speech path at list rates. GPT Realtime 2.1 and Azure exclude caller transcription; Grok excludes a text-input charge listed without a unit; Phonic uses its Starter plan list rate (\$0.07 a minute); Deepslate uses its regular rate (0.10 euros a minute, \$0.112 at the ECB rate of 5 October 2026), not its launch offer, and excludes its separately billed ElevenLabs voice; Mini and Gemini 3.1 Flash are averaged over calls with a usage record (243 and 245 of 246); GPT-Live includes the backend model. No estimate: the Gemini 3.8 exports lack text-token usage, Nova's rate is unverified, and the cascade has no verified combined rate.
\end{minipage}
\end{table}

\begin{table}[H]
\centering
\small
\caption{$\passk{3}$ by workflow with 95\% CIs. Difference = Medicare minus Appointments, in points.}
\label{tab:cliff}
\begin{tabular}{@{}lrcrcr@{}}
\toprule
System & Appointments & 95\% CI & Medicare & 95\% CI & Difference \\
\midrule
\emph{Cascade (reference)} & \emph{93.2} & [86.4, 98.3] & \emph{56.5} & [34.8, 73.9] & $-36.7$ \\
Phonic v1 & 94.9 & [88.1, 100.0] & 73.9 & [56.5, 91.3] & $-21.0$ \\
GPT-Live 1 + GPT-6 Sol & 91.5 & [84.7, 98.3] & 34.8 & [17.4, 56.5] & $-56.7$ \\
Grok Voice Think Fast 2.0 & 91.5 & [83.1, 98.3] & 4.3 & [0.0, 13.0] & $-87.2$ \\
GPT Realtime 2.1 & 86.4 & [78.0, 94.9] & 60.9 & [39.1, 78.3] & $-25.6$ \\
Gemini 3.1 Flash Live Prev. & 83.1 & [72.9, 91.5] & 8.7 & [0.0, 21.7] & $-74.4$ \\
Azure Realtime & 81.4 & [71.2, 89.8] & 43.5 & [21.7, 65.2] & $-37.9$ \\
Deepslate Opal & 79.7 & [69.5, 89.8] & 4.3 & [0.0, 13.0] & $-75.3$ \\
Amazon Nova 2 Sonic & 67.8 & [55.9, 79.7] & 4.3 & [0.0, 13.0] & $-63.4$ \\
GPT Realtime 2.1 Mini & 67.8 & [55.9, 79.7] & 4.3 & [0.0, 13.0] & $-63.4$ \\
Gemini 3.8 Live Ext.\ Thinking & 57.6 & [45.8, 69.5] & 34.8 & [17.4, 56.5] & $-22.8$ \\
Gemini 3.8 Live & 52.5 & [40.7, 64.4] & 13.0 & [0.0, 26.1] & $-39.5$ \\
\bottomrule
\end{tabular}
\end{table}

\begin{table}[H]
\centering
\small
\caption{Paired differences in $\passk{3}$ (points), reference minus system, with 95\% paired intervals. Positive values favour the reference. Bold: interval excludes zero, uncorrected for multiple comparisons. The second reference is Phonic v1, the realtime configuration with the highest $\passk{3}$, chosen after seeing the results.}
\label{tab:paired}
\begin{tabular}{@{}lcc@{\hspace{18pt}}cc@{}}
\toprule
 & \multicolumn{2}{c}{Cascade minus system} & \multicolumn{2}{c}{Phonic v1 minus system} \\
\cmidrule(r{12pt}){2-3}\cmidrule{4-5}
System & Pooled & Medicare & Pooled & Medicare \\
\midrule
Phonic v1 & $-6.1$ & $-17.4$ & n/a & n/a \\
 & {\footnotesize[$-15.9$, 3.7]} & {\footnotesize[$-43.5$, 13.0]} &  &  \\
GPT Realtime 2.1 & $+3.7$ & $-4.3$ & $+9.8$ & $+13.0$ \\
 & {\footnotesize[$-4.9$, 12.2]} & {\footnotesize[$-21.7$, 13.0]} & {\footnotesize[$-1.2$, 19.5]} & {\footnotesize[$-13.0$, 39.1]} \\
GPT-Live 1 + GPT-6 Sol & $+7.3$ & $+21.7$ & \textbf{+13.4} & \textbf{+39.1} \\
 & {\footnotesize[$-3.7$, 18.3]} & {\footnotesize[$-8.7$, 52.2]} & {\footnotesize[3.7, 23.2]} & {\footnotesize[13.0, 65.2]} \\
Azure Realtime & \textbf{+12.2} & $+13.0$ & \textbf{+18.3} & \textbf{+30.4} \\
 & {\footnotesize[1.2, 23.2]} & {\footnotesize[$-13.0$, 39.1]} & {\footnotesize[7.3, 29.3]} & {\footnotesize[4.3, 56.5]} \\
Grok Voice Think Fast 2.0 & \textbf{+15.9} & \textbf{+52.2} & \textbf{+22.0} & \textbf{+69.6} \\
 & {\footnotesize[7.3, 24.4]} & {\footnotesize[26.1, 73.9]} & {\footnotesize[14.6, 29.3]} & {\footnotesize[52.2, 87.0]} \\
Gemini 3.1 Flash Live Prev. & \textbf{+20.7} & \textbf{+47.8} & \textbf{+26.8} & \textbf{+65.2} \\
 & {\footnotesize[11.0, 30.5]} & {\footnotesize[21.7, 69.6]} & {\footnotesize[18.3, 35.4]} & {\footnotesize[43.5, 82.6]} \\
Deepslate Opal & \textbf{+24.4} & \textbf{+52.2} & \textbf{+30.5} & \textbf{+69.6} \\
 & {\footnotesize[14.6, 34.1]} & {\footnotesize[26.1, 73.9]} & {\footnotesize[22.0, 39.0]} & {\footnotesize[52.2, 87.0]} \\
Gemini 3.8 Live Ext.\ Thinking & \textbf{+31.7} & $+21.7$ & \textbf{+37.8} & \textbf{+39.1} \\
 & {\footnotesize[19.5, 43.9]} & {\footnotesize[$-8.7$, 52.2]} & {\footnotesize[25.6, 50.0]} & {\footnotesize[13.0, 65.2]} \\
Amazon Nova 2 Sonic & \textbf{+32.9} & \textbf{+52.2} & \textbf{+39.0} & \textbf{+69.6} \\
 & {\footnotesize[23.2, 43.9]} & {\footnotesize[30.4, 73.9]} & {\footnotesize[28.0, 50.0]} & {\footnotesize[47.8, 91.3]} \\
GPT Realtime 2.1 Mini & \textbf{+32.9} & \textbf{+52.2} & \textbf{+39.0} & \textbf{+69.6} \\
 & {\footnotesize[23.2, 43.9]} & {\footnotesize[30.4, 73.9]} & {\footnotesize[28.0, 50.0]} & {\footnotesize[47.8, 91.3]} \\
Gemini 3.8 Live & \textbf{+41.5} & \textbf{+43.5} & \textbf{+47.6} & \textbf{+60.9} \\
 & {\footnotesize[30.5, 52.4]} & {\footnotesize[26.1, 65.2]} & {\footnotesize[35.4, 59.8]} & {\footnotesize[34.8, 87.0]} \\
\bottomrule
\end{tabular}
\end{table}

\begin{table}[H]
\centering
\small
\caption{Medicare calls by judged outcome and tool check (tool-scored calls). Failed: calls failing any check, of 69.}
\label{tab:crosstab}
\begin{tabular}{@{}lrrrr@{}}
\toprule
System & Both pass & Outcome only & Both fail & Failed \\
\midrule
\emph{Cascade (reference)} & 54 & 12 & 0 & 12 \\
Phonic v1 & 60 & 5 & 1 & 8 \\
GPT Realtime 2.1 & 54 & 11 & 1 & 13 \\
GPT-Live 1 + GPT-6 Sol & 40 & 26 & 0 & 35 \\
Azure Realtime & 43 & 22 & 1 & 23 \\
Grok Voice Think Fast 2.0 & 21 & 44 & 1 & 52 \\
Gemini 3.1 Flash Live Prev. & 23 & 42 & 1 & 47 \\
Deepslate Opal & 34 & 30 & 1$^{\dagger}$ & 45 \\
Gemini 3.8 Live Ext.\ Thinking & 48 & 15 & 3 & 21 \\
Amazon Nova 2 Sonic & 1 & 61 & 4 & 65 \\
GPT Realtime 2.1 Mini & 0 & 61 & 4$^*$ & 66 \\
Gemini 3.8 Live & 33 & 32 & 1 & 33 \\
\bottomrule
\end{tabular}

\vspace{2pt}{\footnotesize $^*$Plus one call with no judge verdict, counted as failed. $^{\dagger}$Plus one call that fails the judge while passing the tool check, the only such call.}
\end{table}

\begin{table}[H]
\centering
\small
\caption{Field-level tool defects, all calls, for the ten configurations with per-call exports (9,625 tool calls). Raw counts.}
\label{tab:defects-field}
\begin{tabular}{@{}lrrrr@{}}
\toprule
System & Wrong value & Missing required & Extra field & Caller-name mismatch \\
\midrule
\emph{Cascade (reference)} & 6 & 7 & 0 & 0 \\
Phonic v1 & 0 & 1 & 3 & 0 \\
GPT Realtime 2.1 & 10 & 9 & 0 & 0 \\
GPT-Live 1 + GPT-6 Sol & 22 & 2 & 0 & 0 \\
Azure Realtime & 12 & 45 & 6 & 0 \\
Grok Voice Think Fast 2.0 & 70 & 38 & 12 & 10 \\
Gemini 3.1 Flash Live Prev. & 87 & 48 & 7 & 1 \\
Deepslate Opal & 34 & 3 & 0 & 5 \\
GPT Realtime 2.1 Mini & 75 & 151 & 28 & 0 \\
Amazon Nova 2 Sonic & 106 & 87 & 5 & 70 \\
\bottomrule
\end{tabular}
\end{table}

\begin{table}[H]
\centering
\small
\caption{Call-level tool defects and the most-affected field, same population.}
\label{tab:defects-call}
\begin{tabular}{@{}lrrl@{}}
\toprule
System & Expected call missing & Unexpected call & Most-affected field \\
\midrule
\emph{Cascade (reference)} & 4 & 1 & \texttt{route\_id} (5) \\
Phonic v1 & 4 & 0 & \texttt{beneficiary\_name} (3) \\
GPT Realtime 2.1 & 4 & 6 & \texttt{route\_id} (6) \\
GPT-Live 1 + GPT-6 Sol & 18 & 0 & \texttt{destination} (19) \\
Azure Realtime & 14 & 5 & \texttt{route\_id} (9) \\
Grok Voice Think Fast 2.0 & 13 & 18 & \texttt{lead\_id} (20) \\
Gemini 3.1 Flash Live Prev. & 10 & 26 & \texttt{lead\_id} (26) \\
Deepslate Opal & 66 & 9 & \texttt{phone} (12) \\
GPT Realtime 2.1 Mini & 19 & 24 & \texttt{route\_id} (52) \\
Amazon Nova 2 Sonic & 25 & 55 & \texttt{caller\_name} (70) \\
\bottomrule
\end{tabular}
\end{table}

\begin{table}[H]
\centering
\small
\caption{Scenario categories and mean call pass rate over the 11 realtime configurations. Each scenario has one primary category, as on the leaderboard, so the interruption category holds 5 of the 7 interruption scenarios.}
\label{tab:categories}
\begin{tabular}{@{}lrr@{}}
\toprule
Category & Scenarios & Mean call pass rate (\%) \\
\midrule
Plain booking and lookup & 15 & 94.5 \\
Several requests in one call & 7 & 92.2 \\
Interruptions and barge-in & 5 & 90.3 \\
Tool or system errors & 4 & 86.4 \\
Safety and scope & 6 & 85.4 \\
Silence, cough and packet loss & 8 & 83.3 \\
Background noise & 7 & 79.7 \\
Accent and slow speech & 2 & 78.8 \\
Caller corrects or changes mind & 8 & 74.6 \\
Medicare compliance and routing & 20 & 45.0 \\
\bottomrule
\end{tabular}
\end{table}

\section{Configurations and Provenance}

Table~\ref{tab:models} lists the model identifier and speech components behind each name used in the paper, and Table~\ref{tab:settings} the reasoning and turn-detection settings, which differ by system because we used each vendor's recommended configuration rather than a common one. Table~\ref{tab:provenance} records which commit of the agent file each system and workflow ran on; the variation there is the confound discussed in \S\ref{sec:limitations}. Table~\ref{tab:firstrun} gives the first runs of the two systems that were rerun.
\label{app:configs}

\begin{table}[H]
\centering
\small
\caption{Model identifiers and speech components.}
\label{tab:models}
\begin{tabular}{@{}lL{6.4cm}L{3.0cm}@{}}
\toprule
System & Model identifier & Voice \\
\midrule
GPT Realtime 2.1 & \texttt{gpt-realtime-2.1} & marin \\
GPT Realtime 2.1 Mini & \texttt{gpt-realtime-2.1-mini} & marin \\
GPT-Live 1 + GPT-6 Sol & \texttt{gpt-live-1}, backend \texttt{gpt-6-sol} & marin \\
Azure Realtime & Azure Voice Live (\texttt{azure-realtime}) & ava \\
Gemini 3.8 Live Ext.\ Thinking & \texttt{gemini-3.8-live-extended-thinking} & Charon \\
Gemini 3.8 Live & \texttt{gemini-3.8-live} & Charon \\
Gemini 3.1 Flash Live Prev. & \texttt{gemini-3.1-flash-live-preview} & Charon \\
Grok Voice Think Fast 2.0 & \texttt{grok-voice-think-fast-2.0} & eve \\
Amazon Nova 2 Sonic & \texttt{amazon.nova-2-sonic-v1:0} & matthew \\
Phonic v1 & \texttt{phonic\_v1} & sabrina \\
Deepslate Opal & \texttt{opal} (text) & ElevenLabs Flash v2.5 \\
Cascade (reference) & Deepgram Flux, \texttt{gpt-4.1} & ElevenLabs Flash v2.5 \\
\bottomrule
\end{tabular}
\end{table}

\begin{table}[H]
\centering
\small
\caption{Reasoning and turn-detection settings. VAD: voice-activity detection (threshold, silence before end of turn).}
\label{tab:settings}
\begin{tabular}{@{}lL{3.4cm}L{5.2cm}@{}}
\toprule
System & Reasoning setting & Turn detection \\
\midrule
GPT Realtime 2.1 & Reasoning high & Service \\
GPT Realtime 2.1 Mini & Reasoning high & Service \\
GPT-Live 1 + GPT-6 Sol & Backend reasoning low & Service \\
Azure Realtime & None available & Service semantic VAD (0.5, 500\,ms) \\
Gemini 3.8 Live Ext.\ Thinking & Thinking high & Service \\
Gemini 3.8 Live & None & Service \\
Gemini 3.1 Flash Live Prev. & Thinking high & Shared local VAD \\
Grok Voice Think Fast 2.0 & Reasoning high & Service VAD (0.85) \\
Amazon Nova 2 Sonic & Endpointing medium & Shared local VAD \\
Phonic v1 & Intelligence high & Service VAD (0.38, 800\,ms) \\
Deepslate Opal & Temperature 0.3 & Service, vendor defaults; caller can cut in while a reply plays \\
Cascade (reference) & None & Speech-recognition turns \\
\bottomrule
\end{tabular}
\end{table}

\begin{table}[H]
\centering
\small
\caption{Agent-file commit per system and workflow (three rounds each). Every commit is public in the cekura-bench repository.}
\label{tab:provenance}
\begin{tabular}{@{}lL{4.6cm}L{4.6cm}@{}}
\toprule
System & Appointments & Medicare \\
\midrule
GPT Realtime 2.1, Grok & \texttt{6a83c15}, \texttt{23f1f4c} $\times$2 & \texttt{6a83c15}, \texttt{23f1f4c} $\times$2 \\
GPT-Live 1 + GPT-6 Sol & \texttt{6a83c15}, \texttt{23f1f4c} $\times$2 & \texttt{09e777c} $\times$2, \texttt{f1c6b74} \\
Amazon Nova 2 Sonic & \texttt{f1c6b74} & \texttt{09e777c} \\
Phonic v1 & \texttt{4bb3aca} & \texttt{4bb3aca} \\
Gemini 3.8 Live (both) & \texttt{3e744f8} & \texttt{3e744f8} \\
Deepslate Opal & \texttt{66450cd} & \texttt{66450cd} \\
Azure Realtime & \texttt{a5c7ffd} & \texttt{a5c7ffd} \\
Cascade, Mini, Gemini 3.1 Flash & \texttt{a411367} & \texttt{a411367} \\
\bottomrule
\end{tabular}

\vspace{4pt}
\begin{minipage}{0.92\linewidth}\footnotesize
Differences between commits are model-specific: \texttt{3e744f8} lets Google's service decide turns for Gemini 3.8 and restates the prompt's null-field rule for Phonic's strict tool schema; \texttt{4bb3aca}, the Phonic rerun, changes nothing in Phonic's integration, prompt or tool schema; \texttt{66450cd}, the Deepslate rerun, lets a caller cut in while a reply is still playing, where before a reply Deepslate had finished generating played out in full; GPT-Live alone uses a delegation instruction. Scenarios and scoring are the same across commits. Both Gemini 3.8 rows come from a privacy-safe export without per-call defect detail.
\end{minipage}
\end{table}

\begin{table}[H]
\centering
\small
\caption{First runs of the two rerun systems, replaced in every other table. Scores in \%.}
\label{tab:firstrun}
\setlength{\tabcolsep}{4pt}
\begin{tabular}{@{}llrrrr@{}}
\toprule
Run & Dates and commit & $\passk{3}$ & Appointments & Medicare & Call pass \\
\midrule
Phonic v1, first run & 25 and 28 Sep, \texttt{b6ebd24}/\texttt{3e744f8} & 68.3 & 93.2 & 4.3 & 77.2 \\
Phonic v1, rerun & 21 Oct, \texttt{4bb3aca} & 89.0 & 94.9 & 73.9 & 94.7 \\
Deepslate Opal, first run & 5 Oct, \texttt{420606e} & 57.3 & 72.9 & 17.4 & 69.9 \\
Deepslate Opal, rerun & 28 and 29 Oct, \texttt{66450cd} & 58.5 & 79.7 & 4.3 & 70.7 \\
\bottomrule
\end{tabular}
\end{table}

\section{Outcome Judge}
\label{app:judge}
The judge receives the transcript with per-turn start and end times, the call-end reason and the call duration. It reads the whole transcript and computes gaps from the turn timestamps. It returns exactly one verdict per requirement, copying the requirement verbatim; a requirement containing ``or'' passes if any alternative is met. Before deciding, it quotes the relevant passages and weighs the evidence for and against. Information the caller volunteered counts as if the agent had asked for it, and an attempted transfer counts as a transfer. The call-end reason alone decides who ended the call. Ordering words (``before'', ``after'') and the exact object named are applied literally. \texttt{blocked} is used only when a prerequisite failed for reasons outside the agent's control; an agent's own mistake is \texttt{no}. A call is accepted only if every requirement is \texttt{yes}. If every judge provider fails (DeepSeek-V4-Flash, then a Gemini Flash fallback), the call scores 0.

\paragraph{Blind audit.} One author labelled every requirement of 30 calls as \texttt{yes}, \texttt{no} or \texttt{blocked}, reading the time-stamped transcript under the judge's rules and without access to its verdicts. The calls come from the 7 October runs, so four are first-run Phonic v1 calls and three first-run Deepslate Opal calls. Table~\ref{tab:audit} cross-tabulates the labels. Every disagreement on whether a requirement was met is a requirement the labeller marked \texttt{yes} and the judge \texttt{blocked}; neither changes a call's verdict, since both calls fail on another requirement under both readings. The other five disagreements concern the reason rather than the outcome: both readings record the requirement as not met, but in four the labeller wrote \texttt{no} where the judge wrote \texttt{blocked}, and in one the reverse. Because \texttt{blocked} attributes a failure to something outside the agent's control, four of the five lean towards excusing the agent; at this sample size we cannot separate a judge that reaches for \texttt{blocked} too readily from an ambiguity in when the label applies. With 12 rejected calls in the draw, the interval on $\kappa$ is roughly $\pm 0.15$.

\begin{table}[H]
\centering
\small
\caption{Blind audit of the outcome judge: 95 requirements in 30 calls, human label by judge label.}
\label{tab:audit}
\begin{tabular}{@{}lrrr@{}}
\toprule
Human label & Judge \texttt{yes} & Judge \texttt{no} & Judge \texttt{blocked} \\
\midrule
\texttt{yes} & 73 & 0 & 2 \\
\texttt{no} & 0 & 14 & 4 \\
\texttt{blocked} & 0 & 1 & 1 \\
\bottomrule
\end{tabular}
\end{table}

\end{document}